\documentclass[11pt,letterpaper]{article}

\usepackage[T1]{fontenc}
\usepackage{lmodern}
\usepackage[hmargin=1in,vmargin=0.9in]{geometry}
\usepackage{graphicx}
\usepackage{booktabs,tabularx}
\usepackage[authoryear,round]{natbib}
\usepackage[hidelinks]{hyperref}

\newcolumntype{Y}{>{\raggedright\arraybackslash}X}
\hypersetup{
  pdftitle={The Optimal Solution to the Wrong Problem? Rethinking Human–AI Collaboration in Optimization Modeling},
  pdfauthor={Shixiang Zhu, Peter Zhang, Holly Wiberg, Rema Padman, Ramayya Krishnan, Jonathan Caulkins},
  pdfkeywords={Optimization modeling, Human-AI collaboration, Decision support, Operations research}
}

\title{The Optimal Solution to the Wrong Problem?\\
Rethinking Human--AI Collaboration in Optimization Modeling}
\author{Shixiang Zhu \quad Peter Zhang \quad Holly Wiberg\\
Rema Padman \quad Ramayya Krishnan \quad Jonathan Caulkins\thanks{The authors are listed in reverse alphabetical order by surname.}\\[0.6em]
\parbox{0.9\textwidth}{\centering\small
All authors are affiliated with the Heinz College of Information Systems and Public Policy at Carnegie Mellon University.}}
\date{}

\begin{document}
\maketitle

\begin{abstract}
Generative AI can translate verbal descriptions of optimization problems into mathematical formulations, write solver code, and explain resulting solutions with increasing proficiency. This raises the possibility that human teams seeking to apply optimization to managerial and policy problems may turn to AI for the formulation and solution steps in the overall process. These advances could broaden access and accelerate model building and interpretation. However, a technically correct model formulation of an incomplete or ambiguous verbal request may misrepresent the true decision situation. Iterating on the problem specification to ensure validity stands to become a central focus of human-AI collaboration in optimization.
Building on the traditional optimization workflow, we distinguish contextual validation, requirement verification, and mathematical verification. A simple example illustrates how four AI systems gave discordant answers to the same underspecified prompt because they introduced different assumptions when formulating the problem. We discuss how problem difficulty, interaction horizon, and the distribution of knowledge and authority across roles may shift the boundary of human--AI collaboration. Delegating model formulation to AI may free human time for consultation and review, with AI support, of missing requirements and implicit assumptions. We hypothesize how these complementary contributions could improve sustained decision quality.

\end{abstract}

\section{Introduction}
\label{sec:introduction}
Organizations use mathematical optimization to address consequential problems. Examples include scheduling workers, allocating resources, and planning services. This is a multistep process that begins with understanding the institutional context and ends with implementing the organizational changes needed to put a mathematical solution into practice~\citep{simon1977newscience}. Traditionally, human analysts have both developed a natural language problem statement and translated it into a mathematical formulation \citep{geoffrion1987structured},
while specialized software, called a solver, computes numerical solutions. In contrast to prior approaches~\citep{raghunathan1993modform}, generative artificial intelligence (GenAI) systems now generate mathematical formulations and solver code for well-specified problems \citep{ahmaditeshnizi2024optimus,huang2025orlm,astorga2025autoformulation,liang2026}. Real-world problem statements, however, are often initially incomplete or ambiguous. We examine what can go wrong when GenAI receives such requests and how human-AI collaboration might improve the broader decision process.

\begin{figure}[!t]
\centering
\includegraphics[width=\textwidth]{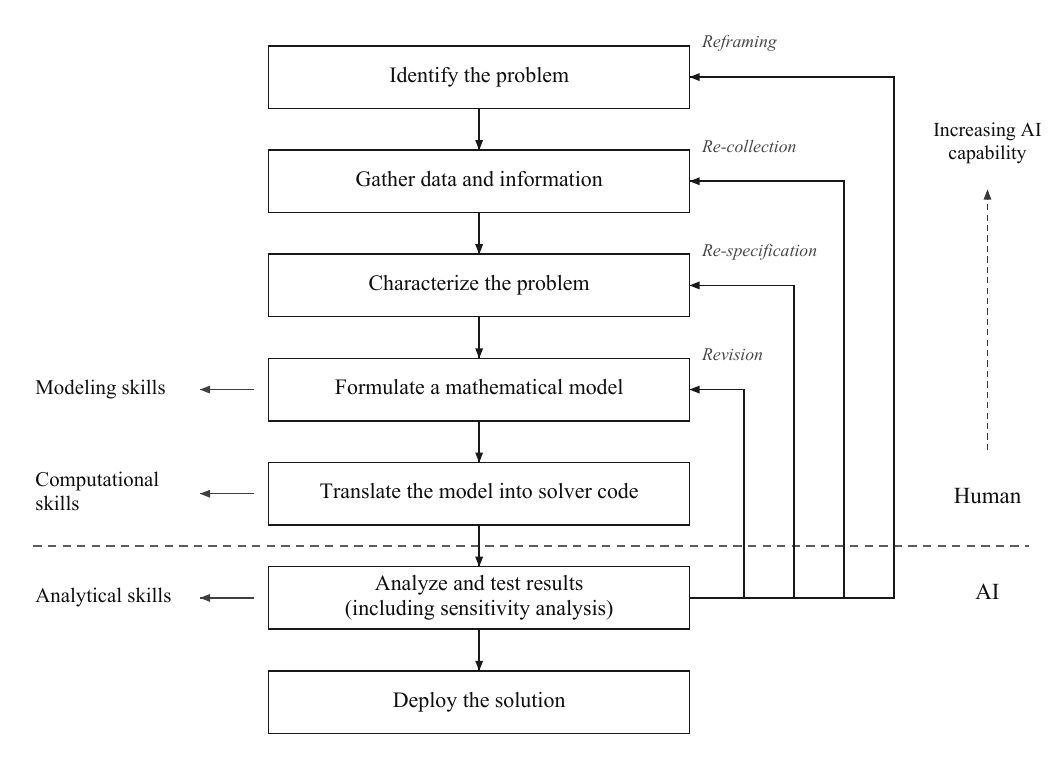}
\caption{The traditional process of applying optimization to a real decision. Solid arrows show main workflow and feedback from analysis to the formulation, problem specification, and data collection. The dashed boundary illustrates a possible allocation of human and AI work, while the upward arrow represents potential AI participation in earlier stages. The boundary varies with capability and context.}
\label{fig:pipeline}
\end{figure}

Figure~\ref{fig:pipeline} places formulation and computation within the overall process of applying mathematical models to support a decision maker or a team working under a common mandate. Modeling experts, domain specialists, decision makers, and other stakeholders contribute through this iterative process to understanding the problem, gathering information, developing a model, and reviewing its recommendations \citep{wasserkrug2024copilot}. Reviewing results may prompt revisions to the problem statement, assumptions, or information collected. Finally, putting a recommendation into practice often introduces non-technical organizational challenges such as training users or gaining buy-in from affected parties.

This perspective highlights three distinct checks needed for a trustworthy solution. First, \emph{contextual validation} asks whether the problem requirements adequately represent the decision situation. Second, \emph{requirement verification} asks whether the mathematical formulation correctly captures those stated requirements. Third, \emph{mathematical verification} asks whether the computational implementation and computed solution faithfully reflect the formulation.
Even if future systems reliably formulate and solve models, verifying a model against stated requirements would not establish that those requirements adequately describe the problem.
Requirements specifications can be incomplete (omitting relevant information) or ambiguous (permitting multiple interpretations).
Furthermore, differences in stakeholder needs and preferences may persist even with complete information. Addressing them requires judgments about whose interests to prioritize, which objectives to pursue, and what trade-offs are acceptable \citep{rittel1973dilemmas}.

Traditionally, modeling teams and stakeholders refine imperfect requirements by reviewing solutions generated from initial formulations. Automating formulation and computation could accelerate this iterative process, but it could also leave unstated assumptions undiscovered until an organization attempts to implement a solution. The evolving problem specification may therefore be the next object of human-AI collaboration: how can the team use successive formulations and solutions to discover and resolve consequential omissions and ambiguities?

Automating formulation may free human time for consultation, interpretation, and review. In addition, AI can directly contribute to problem specification by eliciting missing requirements, exposing assumptions, and clarifying the implications of alternative interpretations \citep{ge2026clarify,drossman2026conversation}. Work on what-if analysis \citep{li2023supplychain,chen2026optichat} and preference elicitation \citep{lawless2024want,kuroki2026lappi} illustrates this potential. We use \emph{complementarity} to mean that a human-AI team performs better than either humans or AI working independently \citep{vaccaro2024combinations,zoller2025,gu2026humans}. Whether these contributions improve the overall decision process remains an open question.

We illustrate these challenges with a classroom diet problem for which four AI systems produce different formulations from the same incomplete request, and extend the discussion to a humanitarian food-assistance model. We then examine how problem difficulty, interaction horizon, and the distribution of knowledge and authority across roles may shape human-AI collaboration.

\section{Illustrating the problem: A diet problem solved four discordant ways}
\label{sec:diet}
\subsection{The diet problem}

We begin by giving AI a toy problem that is often used in introductory Management Science courses.
We use Stigler's ``diet problem''~\citep{stigler1945subsistence} because it is intuitive and its specification choices are easy to follow without an optimization background.

The diet problem asks, for a given menu---in this case a (somewhat dated) excerpt from a Wendy's restaurant menu---what is the ideal order, namely how much of each item to purchase. The classic version seeks the least costly order that meets a list of nutritional requirements, allowing any non-negative quantity of each item, including fractions, so that the problem is a linear program. Restricting quantities to whole portions makes it an integer program, which textbooks defer to later chapters;
restricting them further to binary variables permits at most one of each item. These three unit choices yield three different models of the same menu, and, as we will see, different ``optimal'' meals.

We prompted several Large Language Models (LLMs)\footnote{The four responses, available in full at \url{https://github.com/hwiberg/diet-problem-responses}. They were generated using standard model interfaces with ChatGPT (GPT 5.6, Instant effort; 10/26/2026), ChatGPT (GPT 5.6, High effort, temporary chat; 11/11/2026), Claude (Opus 5.5, High effort, memory off; 11/11/2026), and Gemini (3.6, Thinking, temporary chat; 11/11/2026), each given the identical prompt in a fresh session.} with an intentionally incomplete prompt, simulating the situation in which a human analyst may not always give an ideal prompt. We asked:
\begin{quote}
Given the attached spreadsheet with data on menu items from Wendy's, can you formulate and solve (in Excel) an optimization problem to determine the best meal to order for someone who is concerned about US RDA nutritional requirements, and comment on (1) how easy or hard it would be for the computer to solve a larger version of this sort of problem and (2) any practical considerations you can foresee with implementing the solution?
\end{quote}

The prompt contains ambiguities: \textit{best} does not identify an objective; how much of the day's nutrients should be included in one \textit{meal} is unspecified; and the intended diner's needs and restrictions were not specified. The nutrient requirements demanded the most interpretation: we provided food-level data for twelve nutrients and asked for ``US RDA'' requirements as is standard in textbook diet problems, but that term was retired in 1994, and its successors (FDA Daily Values, Dietary Reference Intakes) stem from different agencies with different granularities and populations \citep{fda2016labeling}. The selection and interpretation of these standards is itself a modeling decision.

All four LLMs (very quickly) returned complete, internally coherent responses, presented in reassuring, thoughtful language. Yet the same prompt yielded four different formulations and four different meals, ranging from a potato and a kids' hamburger for \$2.28 to fractional servings of five foods for \$10.16. Each resolved the prompt's ambiguities on its own, and differently, without seeking clarification; Table~\ref{tab:restaurant} summarizes the consequential differences. Every system acknowledged in text that cost may not capture ``best,'' but then proceeded to optimize cost. Two systems found their initial requirements infeasible, but chose different relaxations to return an answer. The divergence reflects these specification choices, not the math: each model appeared to solve its own formulation correctly. But if one of the four is the ``correct'' answer, the other three cannot be.
There were gaps between what we asked and the formulations given. The AI responses did call attention to some of these modeling assumptions (notably the treatment of the decision variables). However, there were others (which nutrients were or were not included in constraints) where some models made consequential decisions that their associated text did not flag, let alone comment on.

\begin{table}[tb]
\centering
\caption{Diverse modeling choices observed across models.}
\label{tab:restaurant}
\renewcommand{\arraystretch}{1.3}
\begin{tabularx}{\linewidth}{@{}p{0.24\linewidth}Y@{}}
\toprule
Issue & Observed choices across models
\\
\midrule
Meaning of best & All models minimized price (no taste or variety terms)
\\
Planning horizon & Interpreted a meal as one-third of a day, a full day, or ad hoc ``meal-level'' thresholds
\\
Decision variables & Defined order quantities as binary (yes/no), general integer (whole number of servings), or continuous (fractional servings)
\\
Nutrient scope & Added constraints for between 5 to all 12 columns of the nutrients for which we provided data
\\
Reference value choices & Varied between current FDA Daily Values (fiber 28~g, sodium 2,300~mg) vs.\ pre-2016 values (25~g, 2,400~mg) vs.\ ad hoc (sodium 1,500~mg per meal)
\\
Infeasibility handling & Penalized shortfalls, relaxed upper bounds to full-day values, allowed fractional servings
\\
\bottomrule
\end{tabularx}
\end{table}

This was a toy problem, but unstated assumptions become consequential as problems grow in scale and stakes. Consider the World Food Programme's (WFP's) food basket design model, a celebrated success of optimization in practice recognized with the 2021 Edelman Award. It is a diet problem, albieit extended to supply chain planning, and it has transformed food assistance operations of an organization that serves nearly one hundred million people annually~\citep{peters2022world}. Its authors call many of the constraints ``mathematically trivial,'' yet arriving at a usable model took seven years of iteration. It could not have been recovered by a single query, because key constraints were discovered by running the model: each validation round ``often leads to additional constraints being included in subsequent runs.''~\citep{peters2021nutritious}. Iteration allowed modelers to incorporate costs that had not initially been captured and to accommodate local context, such as food preferences, at a slight cost of optimality. Value judgments also had to be built into the formulation, such as how to handle shortfalls when funding could not meet all needs fully.

We used standard consumer interfaces, without system prompts or fine-tuning, to capture general-purpose assistant behavior. In practice, however, an LLM operates inside a harness that decides what tools it invokes and how it engages with users. We next ask how that harness can be designed to support human-AI complementarity.

\section{Exploring the human-AI boundary}

\begin{figure}[!t]
    \centering
    \includegraphics[width=\textwidth]{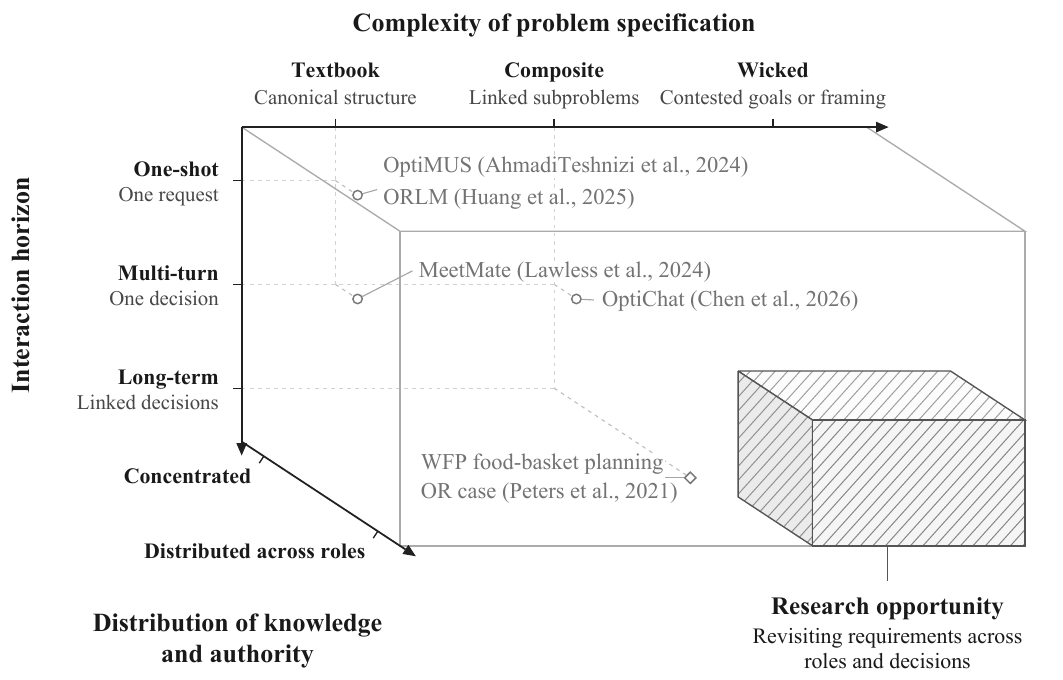}
    \caption{Three dimensions of human-AI collaboration in optimization modeling. The depth axis shows how widely the knowledge and authority needed to specify a problem are distributed. Gray labels illustrate benchmark formulation, interaction within a decision, and planning across decisions.
    Hatching marks a research opportunity for teams revisiting difficult specifications across roles and successive decisions. The axes are schematic.}
    \label{fig:dimensions}
\end{figure}

AI can now mathematically formulate \emph{well-posed} problems and is improving on optimization benchmarks. Yet the simple example above shows divergence across four LLMs in the interpretation of requirements. We hypothesize that this is where human-AI complementarity will emerge, and that the design and evaluation of this interaction warrants attention from our field.

The pipeline in Figure~\ref{fig:pipeline} is iterative, and Figure~\ref{fig:dimensions} shows three dimensions that shape the interplay between humans and AI. The first is the \textit{complexity of problem specification}. A textbook problem, like the diet problem, has a canonical structure even when a particular request leaves some requirements unspecified. A composite problem links identifiable subproblems. In ``wicked'' problems, stakeholders may even disagree on the goals or how to frame the problem, and requirements emerge through engagement~\citep{rittel1973dilemmas}. The second is the \textit{interaction horizon}, which ranges from a one-shot request through multiple turns on one decision to long-term engagement across linked decisions. The third is the \textit{distribution of knowledge and authority}, which may be concentrated or spread across roles. Stakeholders, OR modelers, data owners, and decision makers bring varying domain and technical expertise. The knowledge needed to characterize the model and the authority to approve it often reside with different people. At times, these contributors bring conflicting constraints or priorities. The hatched region highlights the hardest case, in which humans and AI must revisit a difficult specification across successive decisions when knowledge and authority are distributed across roles.

The boundary is further complicated by who the humans in the loop are. The three checks posed in the introduction fall to different roles, which may draw on different capabilities. Mathematical verification becomes an engineering task. Requirement verification remains in the purview of OR modelers, whose training lies at the intersection between context and mathematical formalization. As AI capabilities grow, the burden of verification stands to decrease, yet the expertise needed to recognize mistakes and omissions must be preserved. Contextual validation draws on domain experts and affected stakeholders to identify gaps in those requirements, and on decision makers to judge which trade-offs are acceptable. Here, AI can enable decision makers and domain experts to explore the consequences of modeling assumptions in new ways. Microsoft's OptiGuide~\citep{li2023supplychain} illustrates one attempt via natural language based what-if analysis. This opens up two further questions: whether making what-if analysis and other forms of model assessment more accessible can ultimately improve contextual validation, and how the roles of OR modelers would evolve as a result. We hypothesize that the answers depend on the three dimensions in Figure~\ref{fig:dimensions}: while AI may enable domain experts to formulate, deploy, and maintain mathematical models directly in simpler settings, specialized modeling expertise may become increasingly valuable in helping stakeholders discover, reconcile, and formalize requirements in complex settings.

The complementarities that arise will depend on the relative strengths of each side. We see three plausible sources. First, complementarity may arise when the two parties have different failure modes and can stand in for or de-risk the other, as has been seen in settings such as clinical diagnosis~\citep{zoller2025}.
Second, complementarity may arise when human values are inherently part of the ``value function.'' AI may require less (or no) human input when the value functions contain entirely machine verifiable rewards, as in chess, Go, computer programming, and mathematical proofs. But real-world optimization is generally not so simple.
Third, complementarity may arise when new design layers appear, enabled by newly automated inner loops.
Programming moved from punch cards to Assembly to high-level languages, and at each step humans delegated more mechanics to the machine. Vibe coding continues this progression but with a dramatic jump in what is considered ``mechanical'': now humans can discuss their high-level intent, and the system unravels the intent into complete logical steps. Optimization modeling is undergoing a similar shift. Coding up a formulation, selecting appropriate algorithms, and implementing heuristics were once the technical core of OR training and work, and a bottleneck for adoption. Now, AI allows offloading the mechanics, and the current benchmark performance attests to this remarkable capability~\citep{huang2025orlm,liang2026}.

In many real-world settings, formulation and computation are no longer the principal bottlenecks, but fully characterizing the problem remains hard. The WFP case illustrates how even a composite problem can require years of iteration across multiple roles.

\section{A possible strategy for finding complementarity?}

The discussion above suggests four possible desiderata for AI-assisted optimization. A system should \emph{elicit selectively}, asking about ambiguities that could change the feasible set or optimum (e.g., variable type or nutrient standard). The ``selectivity'' should itself be a dial: from the AI asking every question and the human answering each, to the AI making assumptions explicitly and moving on. It should enable \emph{fast feedback on solutions} by sharing candidate solutions with stakeholders early and often, when new constraints are easier to incorporate, with the level of exposition matched to the user and project stage. It should \emph{broaden participation} by making it easier to gather and synthesize feedback from hard-to-reach communities. It should make the \emph{problem characterization inspectable} by recording the source of each requirement and the feedback from each round.

One approach would pair a case library with one or more critic agents. The library would contain lessons about problem specification from application papers such as the WFP case. AlphaOPT offers a precedent for learning reusable formulation insights from solver feedback~\citep{kong_alphaopt_2026}. Specification lessons, one could conjecture, may transfer between some applications. Critics working alongside a formulation agent could retrieve relevant cases, identify gaps, and prioritize which questions to ask and whom to consult. This would extend work on selective clarification~\citep{ge2026clarify} to settings like the WFP's, where stakeholders hold different information and may disagree on requirements.

Evaluating whether this design yields complementarity is an open empirical question. In a school-scheduling case, \citet{drossman2026conversation} test several optimization-agent designs, including agents with domain-specific prompts and tools, through multi-turn conversations with simulated decision makers. A taxonomy of specification difficulty could guide benchmarks that vary what is missing or contested and introduce new information or requirements after an initial solution. Field studies with real stakeholders should measure decision quality and costs such as elapsed time and review effort across successive decisions.

\section{Conclusion}
\label{sec:conclusion}
Like an eager new hire, AI may fill gaps in a prompt with its own plausible interpretations and jumps to execution rather than refining the problem. Indeed, four systems gave our underspecified prompt four distinct answers. Yet human-AI complementarity may be found in leveraging AI for what it does well and focusing human attention back to the problem and its stakeholders. Used prudently, AI may be able to surface ambiguities, propose formulations, and make trade-offs concrete. Humans contribute contextual knowledge, stakeholder judgments, and decisions about what the organization should commit to doing. The supply of problems worth modeling is effectively infinite, and the binding constraint has always been expert time. AI may loosen this constraint.

We can think of the emerging problem of designing human-AI systems as itself a class of applied optimization problems. Reducing formulation time may simply shift the binding constraints elsewhere. This is an evolving, context-dependent process: the binding constraints will differ across problems, organizations, and users, and change as technology advances. Analyses of such problems may reveal counterintuitive outcomes. For instance, making optimization cheaper could increase rather than decrease the demand for human modeling expertise as many important, previously unreachable decision problems become reachable, a pattern reminiscent of Jevons' paradox.

In the long term, this coexistence may go much beyond the engineering perspectives raised here. Just as the printing press changed how humans disseminate information, AI may fundamentally change how we make decisions. While mathematical optimization is only one lens, it is a revealing one. The design of this human-AI interface may carry implications for how organizations and societies approach decisions well beyond the spreadsheet.

\bibliographystyle{plainnat}
\bibliography{references}

\end{document}